\pdfoutput=1
\documentclass{article}

\usepackage{hyperref}

\makeatletter
\def\input@path{{sty/}}
\makeatother

\usepackage{xcolor}
\usepackage{natbib}
\usepackage{url}
\usepackage{caption}
\usepackage{etoolbox}
\usepackage{graphicx}
\usepackage[notodo]{arxiv}
\usepackage{wrapfig}
\usepackage{amsmath,amssymb,amsfonts}
\usepackage{booktabs}
\usepackage{array}
\usepackage{threeparttable}
\usepackage{makecell}
\usepackage{tabularx}
\usepackage{float}
\usepackage{placeins}
\ifdefined\icmltitle
\icmltitlerunning{Dynamic Perception Model (DPM) for Interpretable Car-Following Modeling}
\arxivfirstpagedate{December 25, 2026}

\makeatletter
\patchcmd{\arxiv@rendernotes}{Corresponding author\par}{Corresponding author: \href{mailto:yunmei.liu@louisville.edu}{yunmei.liu@louisville.edu}\par}{}{\PackageError{main}{Patch of the corresponding author failed}{}}
\renewcommand{\arxiv@preprintfoot}{%
  \shortstack[l]{%
    \rule{3.6cm}{0.4pt}\\[-1pt]%
    \footnotesize\itshape Preprint.%
  }%
}
\makeatother
\fi

\begin{document}

\ifdefined\icmltitle
\icmltitle{Dynamic Perception Model (DPM): A Hybrid Physics and Deep Learning Approach for Interpretable Car-Following Modeling}

\begin{icmlauthorlist}
  \icmlauthor{Yan Chen}{ul}
  \icmlauthor{Yunmei Liu}{ul}
\end{icmlauthorlist}

\icmlaffiliation{ul}{Department of Industrial and Systems Engineering, University of Louisville, Louisville, KY 40292, USA}
\icmlcorrespondingauthor{Yunmei Liu}{yunmei.liu@louisville.edu}

\hypersetup{pdfauthor={Yan Chen, Yunmei Liu}, pdfsubject={}, pdfkeywords={car-following model, physics-guided deep learning, surrounding vehicle, interpretability, traffic simulation}}

\printAffiliationsAndNotice{}
\else
\title{Dynamic Perception Model (DPM): A Hybrid Physics and Deep Learning Approach for Interpretable Car-Following Modeling}
\author{Yan Chen \and Yunmei Liu\thanks{Corresponding author: yunmei.liu@louisville.edu} \\ Department of Industrial and Systems Engineering, University of Louisville, Louisville, KY 40292, USA}
\date{December 25, 2026}
\maketitle
\fi

\begin{abstract}
Car-following (CF) models are the core of microscopic traffic simulation, which is used to evaluate traffic management and automated driving before deployment. On multi-lane freeways, drivers adjust their car following to surrounding vehicles. Existing hybrid CF models do not attribute the influence of surrounding vehicles to each factor through an interpretable behavioral parameter, and they are trained with one simulated vehicle following a recorded leader, whereas in simulation vehicles follow simulated leaders. This paper proposes the Dynamic Perception Model (DPM), a hybrid CF model in which perceivable surrounding traffic factors adjust the desired time headway of the Intelligent Driver Model (IDM) with Shapley attribution to each factor, and the perceived gap and speed difference pass gradually to a new leader. DPM is trained in closed loop with whole lanes simulated. On NGSIM I-80 and US-101 data, the learned effects agree with empirical findings on the anticipation and relaxation around lane changes. In whole-lane simulations, DPM achieves the lowest NRMSE on both sites, 15\% to 22\% lower than that of the IDM and PERL, and 0.7\% and 1.6\% of the followers of recorded cut-ins brake harder than 3~m/s$^2$, against 4.5\% to 11.0\% for both baselines. This research offers a direction for microscopic traffic simulation and driving-behavior modeling in which learned models remain empirically verifiable and support reliable evaluations of traffic management and automated driving.
\end{abstract}

\section{Introduction}
\label{sec:intro}

Microscopic traffic simulation is widely used to evaluate traffic management, bottleneck treatments and automated driving before deployment \citep{lopez2018,treiber2013b}. Its results depend on the car-following (CF) model, which determines how each simulated driver follows the preceding vehicle. On multi-lane freeways, stop-and-go waves and bottleneck capacity drop depend strongly on how drivers respond to surrounding vehicles, particularly lane-changing vehicles \citep{ahn2007,zheng2011}. A CF model for simulation should therefore describe how human drivers dynamically adjust their car-following behavior to perceivable surrounding vehicles, while remaining stable in closed-loop simulation and reproducing macroscopic traffic characteristics.

Existing CF models can be classified into three categories: physics-based, data-driven and hybrid models \citep{mo2021}. Physics-based models, such as the Intelligent Driver Model \citep[IDM;][]{treiber2000}, use analytical equations with a small number of behavioral parameters. Data-driven models learn the mapping from traffic states to driving actions directly from trajectory data using neural networks or reinforcement learning \citep{zhou2017,zhu2018}. Hybrid models combine physics-based models with neural networks to balance interpretability and accuracy \citep{mo2021,chen2024c,long2025}.

For traffic simulation and behavioral analysis, CF models require interpretability, behavioral adaptability and accuracy, so that modeled responses to surrounding vehicles can be validated against empirical knowledge of human driving \citep{zhang2025a,davies2025}. Physics-based models provide direct behavioral interpretability, and existing extensions incorporate hand-specified rules for individual mechanisms such as relaxation after a lane change \citep{laval2008,schakel2012}. Data-driven models can incorporate surrounding vehicles as inputs and output the acceleration directly through a neural network \citep{zhang2019}. Hybrid models retain a physics model and learn an acceleration, a correction to it or time-varying parameters from the subject vehicle and its leader \citep{mo2021,long2025,chen2024c}, or form a virtual leader from attention weights over surrounding vehicles \citep{wang2026}. However, relating several perceivable surrounding traffic factors to a change in a behavioral parameter of the physics model, with the change attributed to each factor on a common scale, has not yet been addressed. In addition, existing hybrid models are trained with a single simulated vehicle following a recorded leader, whereas in traffic simulation every vehicle follows a simulated leader and errors accumulate along the lane \citep{bhattacharyya2023}, degrading macroscopic traffic fidelity.

\begin{figure}[!t]
\centering
\includegraphics[width=\textwidth]{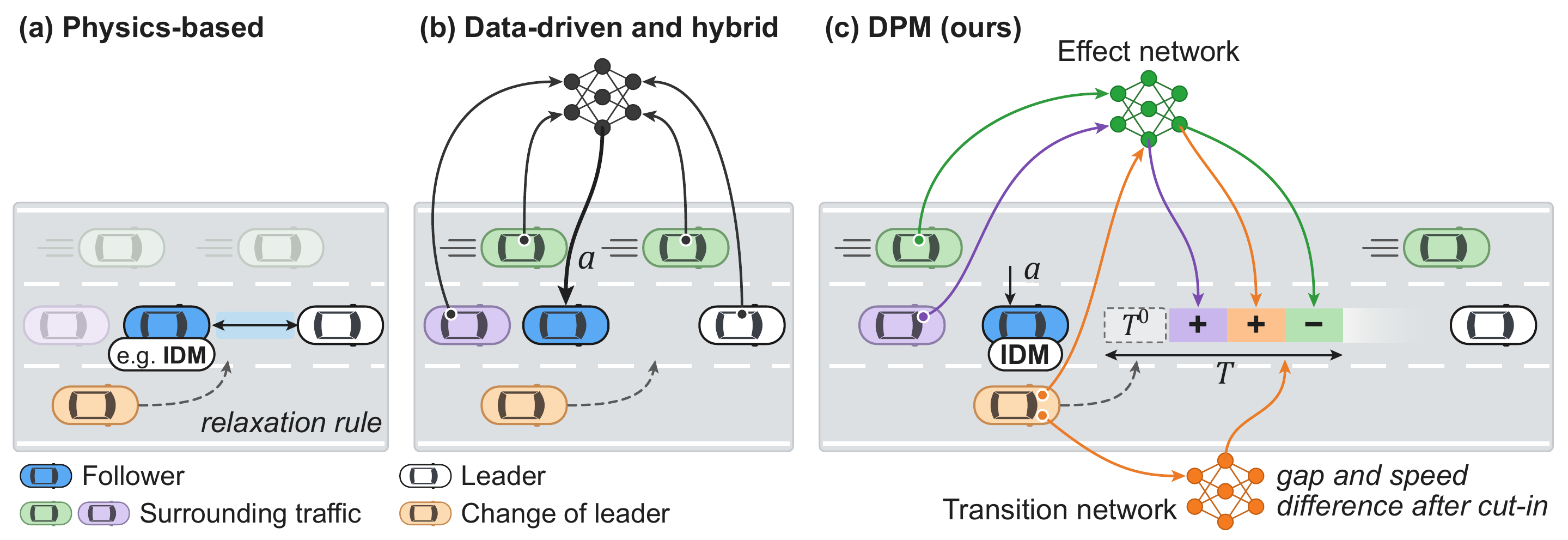}
\caption{How surrounding vehicles enter the car-following model of the follower. (a) Physics-based models, where the response to a cut-in is a rule specified by the modeler. (b) Data-driven and hybrid models, where the surrounding vehicles are inputs of a neural network that outputs the acceleration $a$. (c) DPM, where surrounding traffic factors change the desired time headway $T$ from the base time headway $T^0$, and a cut-in shifts the perceived gap and speed difference.}
\label{fig:overview}
\end{figure}

To address these limitations, we propose the Dynamic Perception Model (DPM), a hybrid CF model that learns how surrounding vehicles change car-following behavior through interpretable quantities of the physics-based model (Fig.~\ref{fig:overview}c). In DPM, perceivable surrounding traffic factors, such as a side vehicle approaching, a rear follower or a faster adjacent lane, lengthen or shorten the desired time headway $T$ relative to the base time headway $T^0$ of the driver. Shapley values attribute this change in $T$ to each factor, showing the contribution of each surrounding vehicle to the headway the driver keeps, so that the learned responses can be checked against empirical findings on human driving. When the leader changes through a cut-in or a lane change of the leader, the gap and speed difference perceived by the driver transition gradually from the previous leader to the new one, producing a smooth response to lane changes ahead. All responses are learned from trajectory data, and we train DPM in closed loop with all vehicles in a lane simulated together, keeping the model accurate and stable when every vehicle follows a simulated leader as in traffic simulation. The main contributions of this paper are as follows:
\begin{itemize}
\item We propose DPM, a hybrid CF model in which surrounding traffic, including a change of leader, changes a behavioral parameter and the perception of the driver in a physics-based model, so that the learned behavior keeps its behavioral meaning.
\item We make learned car-following behavior verifiable. The effects of several surrounding traffic factors are estimated on the common scale of a behavioral parameter, so they can be checked against independent empirical studies of human driving and by a parameter-recovery test.
\item We design a three-stage training process that learns car-following logic from basic to complex levels: the following behavior of each driver, then the responses to surrounding traffic, and finally the remaining dynamics of vehicles interacting along a lane, so that DPM reproduces the car-following patterns of the traffic stream.
\item We establish that a learned CF model can be interpretable and reliable in multi-lane traffic simulation at the same time. On two NGSIM freeway sites, the learned effects of DPM agree with separate empirical studies of human driving, and DPM has the lowest whole-lane error and fewer hard brakes after cut-ins compared with the IDM and PERL.
\end{itemize}

\section{Related work}
\label{sec:related}

\subsection{Physics-based car-following models and their extensions}
\label{sec:related-physical}
\label{sec:related-empirical}

Physics-based CF models express vehicle acceleration as an analytical function of the leader's state, including stimulus-response models \citep{chandler1958,gazis1961}, safety-distance models \citep{gipps1981,krauss1997}, psycho-physical models \citep{wiedemann1974}, and equilibrium-based formulations such as the optimal velocity model, Newell's simplified model, and the IDM \citep{bando1995,newell2002,treiber2000}. Their parameters carry direct behavioral meanings and can be systematically calibrated against trajectory data \citep{punzo2012,punzo2021}, with IDM-based models proving the most robust in validation \citep{he2022}. Because fixed parameters capture only average behavior whereas within-driver behavior fluctuates substantially \citep{kesting2008b,wagner2012}, several extensions allow parameters to vary with the local traffic state, speed variance, task difficulty, perceived risk, or latent driving regimes \citep{treiber2003,treiber2006b,saifuzzaman2015,hamdar2015,wu2025}, though variation in these models depends on aggregate traffic conditions or latent states rather than specific surrounding vehicles.

Specific surrounding vehicles have been added one mechanism at a time, most notably relaxation after a lane change \citep{laval2008,duret2011}, formulated as an exponential recovery of the IDM time headway in LMRS \citep{schakel2012} or as a linearly decaying input correction \citep{keane2021}, alongside lateral discomfort \citep{gunay2007}, rear-vehicle influence \citep{nakayama2001}, and multi-leader anticipation \citep{treiber2006a}. Because these extensions model individual mechanisms in isolation and trigger pre-insertion reactions via unobservable lane-change intentions \citep{schakel2012,kesting2007}, they cannot compare the relative magnitudes of multiple surrounding factors acting together.

Empirical trajectory and detector studies confirm that surrounding vehicles affect following behavior: followers anticipate a lane change beforehand and relax over 10 to 15~s afterward \citep{zheng2013}, adjust more slowly when a leader exits \citep{wang2008}, keep a 10.8\% shorter time headway when tailgated \citep{liu2025a}, adopt shorter spacing next to faster adjacent lanes \citep{ponnu2015,ponnu2017}, and modify headways behind heavy trucks, with studies reporting both longer \citep{aghabayk2012} and shorter \citep{sayer2003,ossen2011} gaps. Because each study isolates a single phenomenon with separate definitions, their effect sizes cannot be directly compared or combined within a simulation model.

\subsection{Data-driven and hybrid car-following models}
\label{sec:related-hybrid}

Learning the behavior from trajectory data without specifying each mechanism, data-driven CF models based on neural networks, recurrent architectures, transformers, and reinforcement learning fit leader-follower trajectories more accurately than calibrated physics models \citep{zhou2017,ma2020,zhu2018,zhu2022}, and some incorporate neighboring vehicles as inputs \citep{zhang2019,deo2018}. Despite lower open-loop errors, purely data-driven models face well-known difficulties in closed-loop simulation: they can produce collisions on benchmarks such as FollowNet \citep{chen2023a} and drift when interacting agents encounter out-of-distribution states \citep{bhattacharyya2023}. PS-GAIL trains its policy with all agents simulated together \citep{bhattacharyya2023}.

Hybrid models combine physics formulations with neural networks in three main ways. First, physics-informed deep learning regularizes neural network outputs using deviations from a physics model while jointly estimating physical parameters \citep{mo2021,geng2023}. Second, residual-learning models calibrate and fix a physics model first and train a network to predict the remaining acceleration error, as in PERL \citep{long2025} and stochastic residual formulations \citep{zhang2024a,zhang2026}, so the network does not change the physical parameters. Third, parameter- or input-generating models use neural networks to output time-varying IDM parameters from recent states or latent styles \citep{chen2024c,zhang2022}, or to construct a weighted virtual leader from surrounding vehicles as in MLCFM \citep{wang2026}. PIDL, PERL and MetaFollower take only the subject vehicle and its leader as inputs \citep{mo2021,long2025,chen2024c}, and these models and MLCFM are trained with one simulated vehicle that follows recorded vehicles \citep{mo2021,long2025,chen2024c,wang2026}, whereas in traffic simulation every vehicle follows a simulated leader and errors accumulate along the lane \citep{bhattacharyya2023}. MLCFM is also tested on platoons in which each follower reacts to the simulated motion of its predecessors \citep{wang2026}.

\subsection{Interpretability in machine learning}
\label{sec:related-interp}

Machine learning models, and deep neural networks in particular, operate as black boxes, prompting the development of explainability methods that have been reviewed for autonomous driving \citep{kuznietsov2024}. Among post-hoc feature attribution approaches, Shapley values originate from cooperative game theory \citep{shapley1953} and have been adapted to explain individual model predictions \citep{vstrumbelj2014}, with SHAP providing a unified framework for computing feature contributions \citep{lundberg2017,lundberg2020}. However, Shapley attributions depend on the baseline reference used for absent features \citep{sundararajan2020}, and when models take many inputs, the values must be approximated \citep{aas2021}.

As an alternative built into network architectures, attention weights are often interpreted as the relative importance of neighboring vehicles, such as in vehicle trajectory prediction \citep{messaoud2021}, deep-learning CF models \citep{wu2019}, and MLCFM \citep{wang2026}, though they yield only normalized relative weights across agents. Within driving behavior research, SHAP and Shapley values have been applied to explain machine-learning lane-change decisions \citep{li2023,shi2025} and the acceleration predicted by a learned CF model \citep{cui2026}. Yet these methods compute post-hoc explanations on a black-box model and attribute its direct output, such as an acceleration or a lane-change probability, instead of decomposing a behavioral parameter that governs the physical equations used in traffic simulation.

\subsection{Positioning of DPM}
\label{sec:related-positioning}

Several challenges still remain in CF modeling as summarized in Table~\ref{tab:related}.
\begin{table}[!htb]
\centering
\caption{Comparison of DPM with existing CF models. Interpretability: car-following logic expressed in parameters with behavioral meaning; behavioral adaptability: dynamic adjustment of car-following behavior to the driving situation; response to surrounding traffic: driver responses to surrounding vehicles besides the leader; macroscopic traffic fidelity: correct reproduction of macroscopic traffic stream characteristics.}
\label{tab:related}
\footnotesize
\setlength{\tabcolsep}{4pt}
\renewcommand{\tabularxcolumn}[1]{m{#1}}
\begin{threeparttable}
\begin{tabularx}{\textwidth}{@{}>{\raggedright\arraybackslash}Xcccc@{}}
\toprule
CF models & Interpretability & \makecell[b]{Behavioral\\adaptability} & \makecell[b]{Response to\\surrounding\\traffic} & \makecell[b]{Macroscopic\\traffic\\fidelity} \\
\midrule
Physics-based CF models\newline \citep{treiber2000} & \checkmark & $\times$ & $\times$ & $\times$ \\
\addlinespace[2pt]
Physics-based extensions\newline (\citealp{keane2021}; \citealp{schakel2012}) & \checkmark & $\times$ & $\triangle$ & $\times$ \\
\addlinespace[2pt]
Data-driven CF models\newline (\citealp{bhattacharyya2023}; \citealp{zhu2022}) & $\times$ & \checkmark & $\triangle$ & $\times$ \\
\addlinespace[2pt]
Hybrid CF models\newline (\citealp{long2025}; \citealp{mo2021}) & $\triangle$ & \checkmark & $\times$ & $\times$ \\
\addlinespace[2pt]
Hybrid CF models with surrounding vehicles\newline \citep{wang2026} & $\triangle$ & \checkmark & \checkmark & $\times$ \\
\midrule
DPM (Ours) & \checkmark & \checkmark & \checkmark & \checkmark \\
\bottomrule
\end{tabularx}
\begin{tablenotes}[flushleft]
\footnotesize
\item \checkmark: yes; $\triangle$: partly, or only some models; $\times$: no.
\end{tablenotes}
\end{threeparttable}
\end{table}
Physics-based CF models express basic car-following logic in parameters with behavioral meaning, but the logic and the calibrated parameters are fixed, and they respond only to the leader. Physics-based extensions add surrounding vehicles one mechanism at a time through rules specified by the modeler. Data-driven models adjust to the recent driving situation and some take neighboring vehicles as inputs, but the response is contained in the output of a neural network. Hybrid models retain a physics model and adjust through a neural network, but take only the leader or form a virtual leader from attention weights that give only relative importance. Most of these models are calibrated or trained on single-vehicle trajectories, and a good fit to them does not ensure macroscopic traffic fidelity when errors accumulate along a simulated lane. These research gaps motivate DPM. Retaining the IDM, DPM learns from trajectory data how surrounding traffic factors change the desired time headway $T$ over time from the base time headway $T^0$, and Shapley values attribute this change to each factor on the common scale of $\log T$. After a change of leader, the perceived gap and speed difference shift gradually to the new leader. Trained in closed loop on whole lanes, DPM achieves macroscopic traffic fidelity.

\section{Dynamic Perception Model}
\label{sec:model}

\begin{figure}[!t]
\centering
\includegraphics[width=\textwidth]{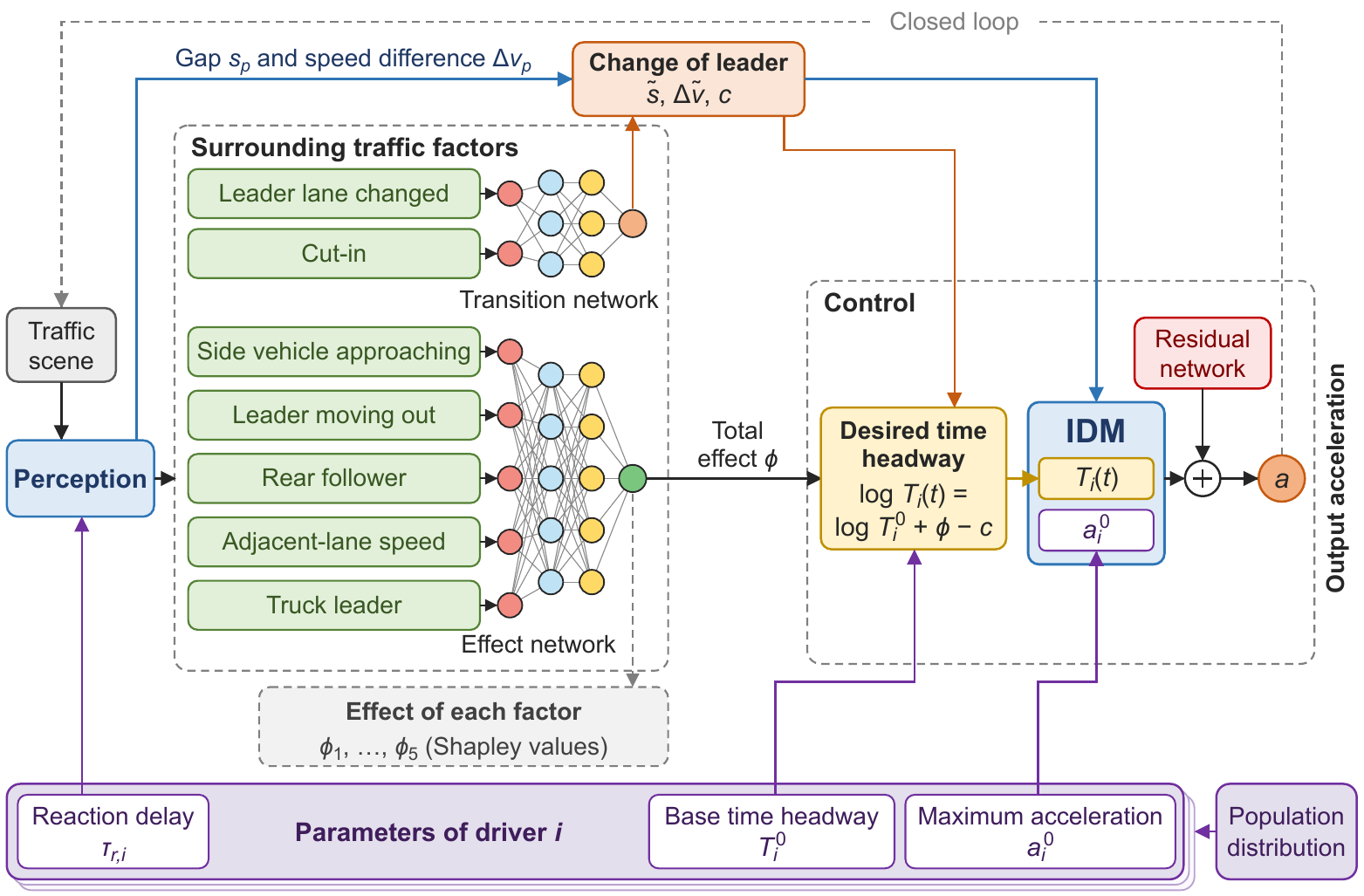}
\caption{Structure of DPM.}
\label{fig:framework}
\end{figure}

This section formulates DPM, a hybrid CF model that integrates the IDM \citep{treiber2000} with neural networks to describe how drivers adjust their car-following behavior to surrounding vehicles. As illustrated in Fig.~\ref{fig:framework}, DPM consists of three components: perception, surrounding traffic factors and control. The perception component introduces a driver-specific reaction delay $\tau_{r,i}$. The surrounding traffic factors change the desired time headway $T_i(t)$ of the IDM and, after a change of leader, the gap and the speed difference used by the IDM. The control component computes the acceleration from the IDM and a learned residual, and the output acceleration updates the traffic scene at the next time step, which forms the closed loop.

\subsection{Perception}
\label{sec:model-perception}

DPM updates the acceleration of the subject vehicle at a control interval of $\Delta t = 0.2$~s. Let $s$ denote the bumper-to-bumper gap between the subject vehicle and its leader, $v$ the speed of the subject vehicle, $v_l$ the speed of the leader and $\Delta v = v - v_l$ the speed difference. The perception component represents the reaction delay $\tau_{r,i}$ of driver $i$: at time $t$, the driver perceives the traffic scene at time $t - \tau_{r,i}$, and the perceived gap, speed and speed difference are
\begin{equation}
s_p(t) = s(t-\tau_{r,i}), \qquad v_p(t) = v(t-\tau_{r,i}), \qquad \Delta v_p(t) = \Delta v(t-\tau_{r,i}).
\label{eq:perception}
\end{equation}
The surrounding traffic factors in Section~\ref{sec:model-factors} are computed from the same delayed traffic scene, so the reaction delay applies to all inputs \citep{treiber2006a}. The reaction delay takes continuous values between 0 and 1.5~s, and the delayed states are obtained by linear interpolation between consecutive frames of the trajectory data.

\subsection{Surrounding traffic factors}
\label{sec:model-factors}

While following the leader, a driver also observes the vehicles in the adjacent lanes and the rear follower \citep{zheng2013,ponnu2015,liu2025a}, and perceives their speeds, lateral movements and vehicle types \citep{wiedemann1974,treiber2006a,gunay2007,sayer2003}. DPM defines seven surrounding traffic factors accordingly and groups them into lateral and longitudinal factors according to the movement of the surrounding vehicles \citep{deo2018}. Lateral factors represent lane changes into or out of the lane of the subject vehicle and form two pairs: side vehicle approaching (before the vehicle becomes the leader) and cut-in (after the leader is replaced by a vehicle at a shorter gap) for lane changes into the lane, and leader moving out (while the leader moves toward the lane line) and leader lane changed (after the leader leaves and is replaced by a vehicle at a longer gap) for lane changes out of the lane. Longitudinal factors represent the time headway, speed and type of surrounding vehicles that stay in their lanes: rear follower, adjacent-lane speed and truck leader. Table~\ref{tab:factors} lists the inputs of each factor, its reference condition, which is the state in which the factor is absent, and the quantities of the IDM that it changes.

\begin{table}[!hb]
\centering
\caption{Surrounding traffic factors of DPM.}
\label{tab:factors}
\footnotesize
\setlength{\tabcolsep}{4pt}
\begin{tabular}{llll}
\toprule
Factor & Inputs & Reference condition & Affects \\
\midrule
\multicolumn{4}{l}{\textit{Lateral factors}} \\
Side vehicle approaching & Lateral speed, distances & Zero lateral speed & $T$ \\
Cut-in & New leader, shorter gap & No change of leader & $\tilde{s}$, $\Delta\tilde{v}$, $T$ \\
Leader moving out & Lateral speed, distance & Zero lateral speed & $T$ \\
Leader lane changed & New leader, longer gap & No change of leader & $\tilde{s}$, $\Delta\tilde{v}$ \\
\midrule
\multicolumn{4}{l}{\textit{Longitudinal factors}} \\
Rear follower & Time headway, speed & Headway $\ge 3$~s or none & $T$ \\
Adjacent-lane speed & Speed relative to leader & Zero relative speed & $T$ \\
Truck leader & Leader type & No truck leader & $T$ \\
\bottomrule
\end{tabular}
\end{table}

The surrounding traffic factors change the desired time headway of the IDM, which determines the equilibrium gap of the driver:
\begin{equation}
\log T_i(t) = \log T_i^{0} + \phi(t) - c(t),
\label{eq:T}
\end{equation}
where $T_i^{0}$ is the base time headway of driver $i$, which is the desired time headway in the absence of all factors, $\phi(t)$ is the total effect of five factors, and $c(t)$ is the lasting change after a cut-in. The desired time headway is the only IDM parameter that varies with the surrounding traffic factors, as in earlier extensions of the IDM \citep{treiber2003,treiber2006b,schakel2012}. If the maximum acceleration and the comfortable deceleration also varied, different combinations of the three parameters could produce the same behavior, and the change in each parameter could not be interpreted.

An effect network models the effect $\phi(t)$ of five factors (side vehicle approaching, leader moving out, rear follower, adjacent-lane speed and truck leader) on $\log T_i$. A single network is used for the five factors, so that the effect of one factor can depend on the others. The number of side vehicles varies over time, so an encoder network $e(\cdot)$ encodes the three inputs $\mathbf{u}_j(t)$ of each side vehicle $j$, and the encodings are summed \citep{zaheer2017}. The input vector $\mathbf{x}(t)$ of the effect network $g(\cdot)$ consists of the summed encoding $\sum_j e(\mathbf{u}_j(t))$ and the inputs of the other four factors in Table~\ref{tab:factors}, where the adjacent-lane speed is smoothed with a first-order lag of time constant $\tau_{\mathrm{adj}}$. The total effect is
\begin{equation}
\phi(t) = B \tanh\!\left(\frac{g(\mathbf{x}(t)) - g(\mathbf{x}_{\mathrm{ref}}(t))}{B}\right),
\label{eq:phi}
\end{equation}
where $\mathbf{x}_{\mathrm{ref}}(t)$ is $\mathbf{x}(t)$ with every factor at its reference condition and $B = 2$ is the bound of the total effect. The total effect is zero when the five factors are absent. Both $e$ and $g$ are fully connected networks with two hidden layers and hyperbolic tangent activation, with 16 and 32 units per layer, respectively.

Cut-in and leader lane changed are the two directions of a change of leader at time $t_c$, when the leader is replaced by another vehicle; at a cut-in, the new leader is removed from side vehicle approaching. After a change of leader, the follower adjusts to the new gap and speed difference gradually, which is known as relaxation \citep{laval2008,schakel2012,keane2021}. A change of leader is modeled separately from the effect network, because the term of the IDM with the speed difference does not depend on $T_i(t)$, so a change of $T_i(t)$ cannot offset a jump in the speed difference. Let $s^{-}$ and $\Delta v^{-}$ denote the gap and the speed difference used by the IDM immediately before $t_c$, and let $s^{+}$ and $\Delta v^{+}$ denote those to the new leader at $t_c$. For $t \ge t_c$, the IDM uses the gap and the speed difference
\begin{equation}
\tilde{s}(t) = s_p(t)\,\bigl(s^{-}/s^{+}\bigr)^{\rho_s(\tau)}, \qquad \Delta\tilde{v}(t) = \Delta v_p(t) + \rho_v(\tau)\,(\Delta v^{-} - \Delta v^{+}),
\label{eq:cutin-transition}
\end{equation}
where $\tau = t - t_c$ is the time since the change and $\rho_s, \rho_v \in [0, 1]$ are the remaining shares of the two jumps. The jump in the gap is applied as a ratio, so that $\tilde{s}(t)$ decreases to zero together with $s_p(t)$ and the interaction term of the IDM increases without bound as the follower comes close to the new leader. The jump in the speed difference is applied as an offset, because the speed difference can be zero or change sign. A transition network $m(\cdot)$ takes the input $\mathbf{w} = \bigl(\log(s^{+}/s^{-}),\ \Delta v^{+} - \Delta v^{-},\ v(t_c)\bigr)$, which is fixed at $t_c$, and covers both directions, as $\log(s^{+}/s^{-})$ is negative for a cut-in and positive for leader lane changed. For each of the two jumps, the output $(\gamma_s, \boldsymbol{\pi}_s, \gamma_v, \boldsymbol{\pi}_v) = m(\mathbf{w})$ gives an initial share $\gamma \in [0, 1]$ and weights $\pi_1, \dots, \pi_6 \ge 0$ that sum to 1 over six time intervals with end points $t_0, \dots, t_6$ of 0, 1, 2, 4, 8, 16 and 30~s:
\begin{equation}
\rho(\tau) = \gamma \Bigl[1 - \sum_{k=1}^{6} \pi_k \min\!\Bigl(1, \max\!\Bigl(0, \frac{\tau - t_{k-1}}{t_k - t_{k-1}}\Bigr)\Bigr)\Bigr].
\label{eq:share}
\end{equation}
For any network weights, $\rho(\tau)$ starts at $\gamma$, decreases piecewise linearly, is zero after 30~s and does not increase with time. The transition network is a fully connected network with two hidden layers of 16 units. When the leader changes again, the running transition ends, and the gap and the speed difference used by the IDM at that time become $s^{-}$ and $\Delta v^{-}$ of the new event.

After the relaxation, the follower of a vehicle that cut in keeps a different desired time headway for a longer time, which \citet{zheng2013} reported as a change in the driver characteristics of the immediate follower of a lane-changing vehicle. In DPM, this lasting change enters $\log T_i$ as $-c(t)$ in Eq.~\eqref{eq:T}. The evidence concerns the follower of a vehicle that changes into its lane, so $c(t)$ starts only at a cut-in and is not changed by leader lane changed. Before the first cut-in, $c(t) = 0$; after a cut-in, $c(t)$ approaches a level $c_{\infty,i}$ exponentially with time constant $\tau_c$:
\begin{equation}
c(t + \Delta t) = c_{\infty,i} + \bigl[c(t) - c_{\infty,i}\bigr] \exp(-\Delta t / \tau_c),
\label{eq:cutin-recovery}
\end{equation}
\begin{equation}
c_{\infty,i} = c_0 + \kappa \bigl(\log T_i^{0} - \log T_{\mathrm{ref}}\bigr),
\label{eq:cutin-level}
\end{equation}
where $T_{\mathrm{ref}}$ is the median base time headway of the population, $-c_0$ is the lasting change in $\log T$ for a driver with $T_i^{0} = T_{\mathrm{ref}}$, and $\kappa$ lets this change depend on the base time headway of the driver, which represents the regression toward the average driver \citep{zheng2013}. The lasting change $c(t)$ is bounded to $[-1.5, 1.5]$.

After training, the total effect $\phi(t)$ is decomposed into the effect of each factor with Shapley values for interpretation \citep{shapley1953,lundberg2017}. Let $\mathcal{K} = \{1, \dots, 5\}$ denote the five factors of the effect network, and let $\Phi_t(\mathcal{S})$ denote the total effect in Eq.~\eqref{eq:phi} when the factors in $\mathcal{S} \subseteq \mathcal{K}$ take their inputs at time $t$ and the other factors are at their reference conditions. The effect of factor $k$ is
\begin{equation}
\phi_k(t) = \sum_{\mathcal{S} \subseteq \mathcal{K} \setminus \{k\}} \frac{|\mathcal{S}|!\,\bigl(|\mathcal{K}| - |\mathcal{S}| - 1\bigr)!}{|\mathcal{K}|!} \Bigl[\Phi_t\bigl(\mathcal{S} \cup \{k\}\bigr) - \Phi_t(\mathcal{S})\Bigr].
\label{eq:shapley}
\end{equation}
The effects sum to the total effect, $\sum_{k \in \mathcal{K}} \phi_k(t) = \phi(t)$, and $\phi_k(t) = 0$ for a factor at its reference condition. With five factors, Eq.~\eqref{eq:shapley} is evaluated exactly over the 32 subsets without a sampling approximation, with the reference conditions of Table~\ref{tab:factors} as the baseline.

\subsection{Control}
\label{sec:model-control}

The control component computes the acceleration of the subject vehicle as
\begin{equation}
a(t) = a_{\mathrm{IDM}}(t) + r(t),
\label{eq:acc}
\end{equation}
where $a_{\mathrm{IDM}}(t)$ is the acceleration of the physics model and $r(t)$ is a learned residual, which improves the prediction accuracy while the physics model is retained \citep{long2025,liang2025}.

The IDM \citep{treiber2000} is adopted as the physics model, because its parameters have a direct behavioral meaning and IDM-based models are robust in validation \citep{he2022}. The IDM acceleration is
\begin{equation}
a_{\mathrm{IDM}}(t) = a_i^{0} \left[1 - \left(\frac{v_p(t)}{v_0}\right)^{4} - \left(\frac{s^{*}(t)}{s_p(t)}\right)^{2}\right],
\label{eq:ctrl}
\end{equation}
\begin{equation}
s^{*}(t) = s_0 + \max\!\left(0,\; v_p(t)\, T_i(t) + \frac{v_p(t)\, \Delta v_p(t)}{2\sqrt{a_i^{0} b^{0}}}\right),
\label{eq:sstar}
\end{equation}

\begin{wraptable}{r}{0.5\textwidth}
\centering
\caption{Parameters of DPM.}
\label{tab:params}
\footnotesize
\setlength{\tabcolsep}{3pt}
\begin{tabular}{ll}
\toprule
Symbol & Description \\
\midrule
$\tau_{r,i}$ & Reaction delay \\
$T_i^{0}$ & Base time headway \\
$a_i^{0}$ & Maximum acceleration \\
$b^{0}$ & Comfortable deceleration \\
$v_0$ & Desired speed \\
$s_0$ & Minimum gap \\
$e$, $g$ & Encoder and effect networks \\
$\tau_{\mathrm{adj}}$ & Smoothing of adjacent-lane speed \\
$m$ & Transition network \\
$c_0$, $\kappa$, $\tau_c$ & Lasting change after a cut-in \\
$h$ & Residual network \\
$\boldsymbol{\mu}$, $\boldsymbol{\Sigma}$ & Population distribution \\
\bottomrule
\end{tabular}
\vspace{-0.4\baselineskip}
\end{wraptable}

\noindent where $a_i^{0}$ is the maximum acceleration, $b^{0}$ is the comfortable deceleration, $v_0$ is the desired speed, $s_0$ is the minimum gap and $T_i(t)$ is the desired time headway in Eq.~\eqref{eq:T}. After a change of leader, $s_p$ and $\Delta v_p$ in Eqs.~\eqref{eq:ctrl} and~\eqref{eq:sstar} are replaced by $\tilde{s}$ and $\Delta\tilde{v}$ of Eq.~\eqref{eq:cutin-transition}. The desired speed $v_0$ and the minimum gap $s_0$ are set before training from the speed limit and from the gaps between standing vehicles in the data (Section~\ref{sec:training-procedure}).

The residual represents the acceleration that the IDM and the surrounding traffic factors do not describe. A residual network $h(\cdot)$ predicts it from the recent motion of the subject vehicle and the three vehicles ahead \citep{long2025}. Let $\mathbf{z}(t)$ denote the vector of the three gaps between consecutive vehicles, the four speeds and the four accelerations of these vehicles at time $t$. At time $t_0$, the residual network predicts the residuals of the following $T_f = 5$~s from the history $\mathbf{Z}(t_0)$ of $\mathbf{z}$ over the past $T_b = 5$~s:
\begin{equation}
\bigl[r(t_0),\, r(t_0 + \Delta t),\, \dots,\, r(t_0 + T_f - \Delta t)\bigr] = h\bigl(\mathbf{Z}(t_0)\bigr),
\label{eq:residual}
\end{equation}
which gives one residual for each control interval; a new prediction is made every 5~s from the latest history. In closed-loop simulation, the history contains the simulated states of the subject vehicle. The residual network consists of two long short-term memory (LSTM) layers with 128 and 64 units and a linear output layer \citep{long2025}.

The residual is limited to the range from $-2$ to $2$~m/s$^2$, and it is not added when no leader is present within 120~m or during the first 5~s after the vehicle enters a lane, when the history of the vehicles ahead is incomplete. The output acceleration is limited to the range from $-9$ to $4$~m/s$^2$, and the gap is set to 200~m when no leader is present within 120~m.

Each vehicle in the trajectory data is treated as one driver. Table~\ref{tab:params} lists the parameters of DPM.

\section{Model training}
\label{sec:training-process}

\begin{figure}[H]
\centering
\includegraphics[width=\textwidth]{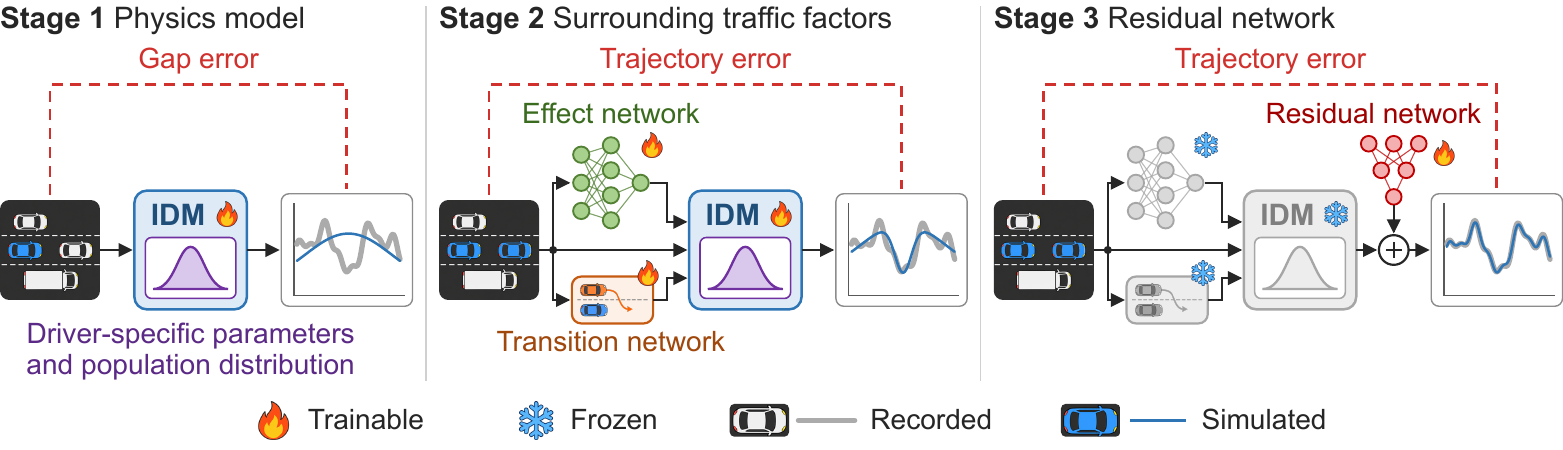}
\caption{General training process of DPM.}
\label{fig:training}
\end{figure}

As illustrated in Fig.~\ref{fig:training}, DPM is trained in three successive stages: the physics model first, the surrounding traffic factors second and the residual network last. This order preserves the behavioral roles of the IDM and the surrounding traffic factors. The components trained in a stage are frozen in the later stages, except that the base time headway of each driver and its population distribution are estimated again in Stage 2.

\subsection{Loss function and parameter estimation}
\label{sec:training-loss}

DPM is trained on single-vehicle samples and lane samples extracted from the vehicle trajectories. In a single-vehicle sample, one subject vehicle is simulated by DPM in closed loop while the surrounding vehicles move as recorded. In a lane sample, all vehicles of one lane are simulated together by DPM, so that each follows a simulated leader, while the first vehicle of the lane and the vehicles of the other lanes move as recorded \citep{bhattacharyya2023}. The trajectory error $E_n$ of a simulated vehicle in sample $n$ is the sum of the normalized root mean square errors (NRMSE) of the gap, the speed and the acceleration, as recommended for the calibration of CF models \citep{punzo2021}:
\begin{equation}
E_n = \mathrm{NRMSE}(s) + \mathrm{NRMSE}(v) + \mathrm{NRMSE}(a),
\label{eq:error}
\end{equation}
\begin{equation}
\mathrm{NRMSE}(x) = \sqrt{\frac{\sum_{t} \bigl(\hat{x}(t) - x(t)\bigr)^{2}}{\sum_{t} x(t)^{2}}},
\label{eq:nrmse}
\end{equation}
where $\hat{x}(t)$ and $x(t)$ are the simulated and the recorded values of a variable $x$.

To represent the differences between drivers and the correlations of their parameters \citep{ossen2011,kim2011}, the log-transformed driver-specific parameters $\boldsymbol{\psi}_i = \bigl(\log T_i^{0}, \log a_i^{0}, \log \tau_{r,i}\bigr)$ of driver $i$ follow a multivariate normal population distribution \citep{zhang2024a}:
\begin{equation}
\boldsymbol{\psi}_i \sim \mathcal{N}(\boldsymbol{\mu}, \boldsymbol{\Sigma}),
\label{eq:population}
\end{equation}
where $\boldsymbol{\mu}$ is the mean and $\boldsymbol{\Sigma}$ is a full covariance matrix. The posterior of $\boldsymbol{\psi}_i$ is approximated by a normal distribution $q(\boldsymbol{\psi}_i)$, and the driver-specific parameters and the population distribution are estimated jointly by minimizing
\begin{equation}
\mathcal{L} = \sum_{i} \Bigl[\lambda \sum_{n \in \mathcal{D}_i} \mathbb{E}_{q}\bigl[E_n\bigr] + \mathrm{KL}\bigl(q(\boldsymbol{\psi}_i) \,\|\, \mathcal{N}(\boldsymbol{\mu}, \boldsymbol{\Sigma})\bigr)\Bigr] - \log p(\boldsymbol{\mu}, \boldsymbol{\Sigma}),
\label{eq:loss}
\end{equation}
where $\mathcal{D}_i$ is the set of samples of driver $i$, $\lambda = 1$ is the weight of the trajectory error, $\mathrm{KL}$ is the Kullback--Leibler divergence and $p(\boldsymbol{\mu}, \boldsymbol{\Sigma})$ is the prior of the population distribution. Eq.~\eqref{eq:loss} is a generalized Bayesian update in which $\lambda E_n$ replaces the negative log-likelihood \citep{bissiri2016}. The posterior mean of $\boldsymbol{\psi}_i$ is used for prediction.

\subsection{Training process}
\label{sec:training-procedure}

Let $\boldsymbol{\theta}_{\mathrm{P}}$ denote the parameters of the physics model, which are the comfortable deceleration, the posteriors $q(\boldsymbol{\psi}_i)$ of the driver-specific parameters and their population distribution, and let $\boldsymbol{\theta}_{\mathrm{F}}$ and $\boldsymbol{\theta}_{\mathrm{R}}$ denote the parameters of the surrounding traffic factors and of the residual network (Table~\ref{tab:params}).

Stage 1 trains the physics model on the single-vehicle samples without the surrounding traffic factors and the residual network, so DPM reduces to the IDM with a reaction delay and a constant desired time headway $T_i(t) = T_i^{0}$ for each driver. Both data sets record congested traffic that does not constrain the desired speed, so $v_0$ is set to the maximum speed limit of 65~mph (29.06~m/s) on California freeways, and $s_0$ is set to the median gap between standing vehicles in the training data (2.7~m on I-80 and 2.9~m on US-101). The parameters $\boldsymbol{\theta}_{\mathrm{P}}$ are obtained by minimizing $\mathcal{L}$ in Eq.~\eqref{eq:loss} with the gap error $\mathrm{NRMSE}(s)$ as the error term:
\begin{equation}
\boldsymbol{\theta}_{\mathrm{P}}^{(1)} = \arg\min_{\boldsymbol{\theta}_{\mathrm{P}}} \mathcal{L}\bigl(\boldsymbol{\theta}_{\mathrm{P}}\bigr) \quad \text{with } \phi(t) = 0,\; c(t) = 0,\; r(t) = 0.
\label{eq:stage1}
\end{equation}
Only the gap error is used, because with the acceleration error the estimated maximum acceleration is low and the simulated vehicles accelerate less than the recorded ones. The reaction delay is estimated together with the IDM parameters; otherwise the IDM parameters would be fitted to the delayed response, for example with a lower maximum acceleration. After Stage 1, the reference time headway $T_{\mathrm{ref}}$ in Eq.~\eqref{eq:cutin-level} is set to the median base time headway of the population distribution and frozen.

Stage 2 adds the effect network, the transition network and the lasting change after a cut-in, so the desired time headway follows Eq.~\eqref{eq:T}. The parameters $\boldsymbol{\theta}_{\mathrm{F}}$ are trained together with the base time headway $T_i^{0}$ of each driver and its population distribution, using the trajectory error $E_n$ as the error term:
\begin{equation}
\bigl(\boldsymbol{\theta}_{\mathrm{P}}^{*}, \boldsymbol{\theta}_{\mathrm{F}}^{*}\bigr) = \arg\min_{\boldsymbol{\theta}_{\mathrm{P}},\, \boldsymbol{\theta}_{\mathrm{F}}} \mathcal{L}\bigl(\boldsymbol{\theta}_{\mathrm{P}}, \boldsymbol{\theta}_{\mathrm{F}}\bigr) \quad \text{with } r(t) = 0,
\label{eq:stage2}
\end{equation}
where the maximum acceleration, the reaction delay and the comfortable deceleration keep their values from Stage 1. The base time headway is estimated again, because its value from Stage 1 includes the mean effect of the surrounding vehicles on the driver, whereas $T_i^{0}$ in Eq.~\eqref{eq:T} is the desired time headway in the absence of all factors. The speed and acceleration errors are included because the factors also change the speed and the acceleration, for example the deceleration after a cut-in. Stage 2 trains first on the single-vehicle samples and then on the lane samples, where the loss includes the propagation of errors along the lane and the gradient passes through the simulated leaders.

Stage 3 trains the residual network with $\boldsymbol{\theta}_{\mathrm{P}}^{*}$ and $\boldsymbol{\theta}_{\mathrm{F}}^{*}$ frozen and the driver-specific parameters at their posterior means. The residual network is first fitted to the acceleration error that remains after Stage 2 along the recorded trajectories by solving
\begin{equation}
\min_{\boldsymbol{\theta}_{\mathrm{R}}} \sum_{n} \sum_{t} \bigl[a(t) - \tilde{a}_{\mathrm{IDM}}(t) - \tilde{r}(t)\bigr]^{2},
\label{eq:stage3-init}
\end{equation}
where $a(t)$ is the recorded acceleration in sample $n$, $\tilde{a}_{\mathrm{IDM}}(t)$ is the IDM acceleration computed from the recorded states with $\boldsymbol{\theta}_{\mathrm{P}}^{*}$ and $\boldsymbol{\theta}_{\mathrm{F}}^{*}$, and $\tilde{r}(t)$ is the residual predicted from the recorded history \citep{long2025}. It is then trained in closed loop on the lane samples by minimizing the mean trajectory error of the simulated vehicles:
\begin{equation}
\boldsymbol{\theta}_{\mathrm{R}}^{*} = \arg\min_{\boldsymbol{\theta}_{\mathrm{R}}} \sum_{n} E_n\bigl(\boldsymbol{\theta}_{\mathrm{P}}^{*}, \boldsymbol{\theta}_{\mathrm{F}}^{*}, \boldsymbol{\theta}_{\mathrm{R}}\bigr),
\label{eq:stage3}
\end{equation}
where the residuals are predicted from the simulated histories. The closed-loop training gives the residual network the simulated histories that it receives in traffic simulation.

\section{Experiments on trajectory data}
\label{sec:traj}

\subsection{Experimental settings}
\label{sec:data}
\label{sec:data-windows}
\label{sec:training-split}

\paragraph{Datasets} DPM is trained and tested on the Next Generation Simulation (NGSIM) trajectory data from two freeway sites in California, I-80 in Emeryville and US-101 in Los Angeles \citep{fhwa2016}. Each data set records the positions of all vehicles at 10~Hz over three periods of 15~min, which cover the traffic states from the build-up of congestion to congested flow (Table~\ref{tab:data}). The positions are denoised by symmetric exponential smoothing \citep{thiemann2008}. Passenger cars outside the high-occupancy vehicle (HOV) lane are selected as subject vehicles, while trucks, motorcycles and the vehicles in the HOV lane are considered only as surrounding vehicles.

\paragraph{Samples} Each single-vehicle sample is a segment of 15~s of a subject vehicle, sampled every 5~s \citep{deo2018,zhu2022}; the subject vehicle moves as recorded in the first 5~s and is simulated in closed loop in the following 10~s. Once the simulated vehicle has left its recorded position, the gap at a recorded cut-in differs from the recorded one, so the simulation of a single-vehicle sample ends at the first cut-in. Each cut-in has its own event sample, in which the subject vehicle moves as recorded for 5~s and is then simulated from 3~s before the cut-in to 7~s after it or to the next cut-in. A lane sample covers all vehicles of one through lane over 20~s, with a new lane sample every 5~s. The vehicles move as recorded in the first 5~s, and the subject vehicles are simulated together in the following 15~s. The follower of a recorded cut-in moves as recorded in the simulation of the lane and is simulated alone behind its recorded leaders over the event sample of the cut-in. 

\begin{table}[!htb]
\centering
\caption{Characteristics of trajectory data and samples.}
\label{tab:data}
\footnotesize
\setlength{\tabcolsep}{6pt}
\begin{tabular}{llrrr}
\toprule
Site & Period & Subject vehicles & Samples & Mean speed (m/s) \\
\midrule
I-80 & 4:00--4:15 p.m. & 1613 & 17,813 & 6.7 \\
 & 5:00--5:15 p.m. & 1383 & 22,168 & 4.7 \\
 & 5:15--5:30 p.m. & 1354 & 25,528 & 4.1 \\
 & Total & 4350 & 65,509 & 5.0 \\
\midrule
US-101 & 7:50--8:05 a.m. & 2081 & 18,411 & 11.4 \\
 & 8:05--8:20 a.m. & 1948 & 22,913 & 8.7 \\
 & 8:20--8:35 a.m. & 1862 & 25,335 & 7.7 \\
 & Total & 5891 & 66,659 & 9.1 \\
\bottomrule
\end{tabular}
\end{table}

\paragraph{Data split} DPM is trained and evaluated on each site separately with a five-fold cross-validation. The subject vehicles of each period are divided into five blocks by the time at which they enter the segment, so that all samples of a vehicle are in the same fold, and 10\% of the training vehicles are held out as validation vehicles for early stopping. Since the driver-specific parameters of the test vehicles are unknown, they are first estimated on a support set, which contains the first third of the record of each test vehicle, and all models are then evaluated on a query set, which contains the remaining two thirds \citep{chen2024c}. The maximum acceleration and the reaction delay are estimated with the model of Stage 1, and the base time headway is then estimated with the complete model.
\paragraph{Baselines} DPM is compared with four existing CF models: the IDM \citep{treiber2000}, PIDL \citep{mo2021}, PERL \citep{long2025} and FollowNet \citep{chen2023a}, for which both the fully connected network (NN) and the LSTM network are tested. The IDM has the same driver-specific parameters as DPM, including the reaction delay, and is calibrated in the conventional way by minimizing the trajectory error over all its parameters, including the desired speed and the minimum gap. PERL uses the same residual network as DPM, and PIDL and FollowNet adopt the settings of the original studies. All models update the acceleration every 0.2~s and are tested by closed-loop simulation on the same query sets.

\subsection{Main results}
\label{sec:results-accuracy}

\paragraph{Overall performance} According to the results shown in Table~\ref{tab:accuracy}, DPM reaches state-of-the-art trajectory accuracy while keeping the collision rate close to zero. DPM has the lowest NRMSE on both sites. On I-80, it matches FollowNet LSTM (paired $t$-test, $p = 0.84$) and outperforms the IDM, PIDL and PERL; on US-101, it outperforms all baselines, including FollowNet LSTM ($p = 0.003$). FollowNet NN is unstable across folds, with an NRMSE above 5 in four folds on I-80 and in two folds on US-101. The collision rate of DPM is at most 0.010\%, the lowest on US-101 and close to the lowest on I-80, whereas PIDL reaches 5.3\% and 3.6\%.

\begin{table}[!b]
\centering
\caption{Accuracy in the lane samples (five-fold mean $\pm$ standard deviation; $p$-value of the paired $t$-test of the NRMSE against DPM; the best value of each site in bold).}
\label{tab:accuracy}
\footnotesize
\renewcommand{\arraystretch}{0.92}
\setlength{\tabcolsep}{9.5pt}
\begin{threeparttable}
\begin{tabular}{llccc}
\toprule
Site & Model & NRMSE $\downarrow$ & $p$-value & Collision rate (\%) $\downarrow$ \\
\midrule
I-80 & IDM & 1.140 $\pm$ 0.111 & 0.001 & 0.157 \\
 & PIDL & 1.127 $\pm$ 0.065 & $<$0.001 & 5.302 \\
 & FollowNet NN & 5.747 $\pm$ 2.711 & 0.017 & \textbf{0.007} \\
 & FollowNet LSTM & 0.971 $\pm$ 0.061 & 0.841 & 0.009 \\
 & PERL & 1.174 $\pm$ 0.105 & $<$0.001 & 0.021 \\
 & DPM (Ours) & {\bfseries\boldmath 0.969 $\pm$ 0.068} & -- & 0.010 \\
\midrule
US-101 & IDM & 0.996 $\pm$ 0.036 & $<$0.001 & 0.064 \\
 & PIDL & 1.041 $\pm$ 0.154 & 0.020 & 3.644 \\
 & FollowNet NN & 2.643 $\pm$ 2.445 & 0.161 & 0.016 \\
 & FollowNet LSTM & 0.872 $\pm$ 0.036 & 0.003 & 0.062 \\
 & PERL & 0.939 $\pm$ 0.023 & $<$0.001 & 0.010 \\
 & DPM (Ours) & {\bfseries\boldmath 0.777 $\pm$ 0.023} & -- & \textbf{0.002} \\
\bottomrule
\end{tabular}
\end{threeparttable}
\end{table}

\begin{figure}[t]
\centering
\includegraphics[width=\textwidth]{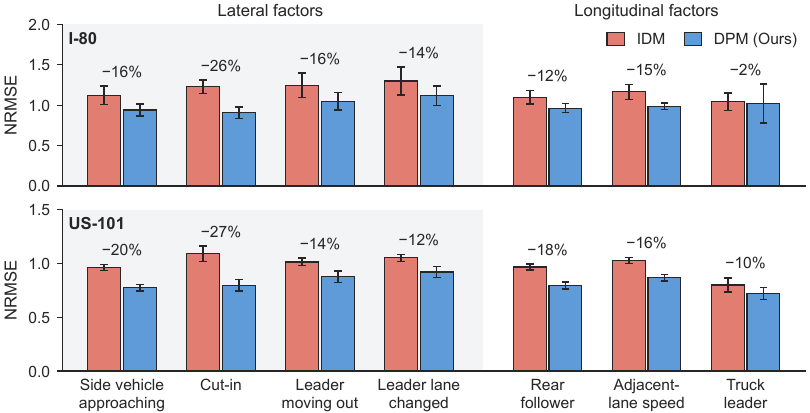}
\caption{NRMSE of the IDM and DPM in the lane samples with each surrounding traffic factor present (mean and standard deviation over the five folds), with the change of DPM relative to the IDM.}
\label{fig:error-factor}
\end{figure}

\paragraph{Accuracy by surrounding traffic factor} Fig.~\ref{fig:error-factor} compares the NRMSE of DPM and the IDM in the lane samples for the simulated vehicles with each surrounding traffic factor of Table~\ref{tab:factors} present, with the followers of recorded cut-ins counted in the cut-in group. DPM has a lower NRMSE than the IDM in all seven groups on both sites ($p \le 0.006$), except for truck leader on I-80 ($p = 0.78$). The reduction is largest in the cut-in group (26\% on I-80 and 27\% on US-101), and in the other groups it is close to the reduction over all simulated vehicles (15\% on I-80 and 22\% on US-101).

\subsection{Effects of surrounding traffic factors}
\label{sec:results-factors}
\label{sec:results-identifiability}

\begin{figure}[!t]
\centering
\includegraphics[width=0.94\textwidth]{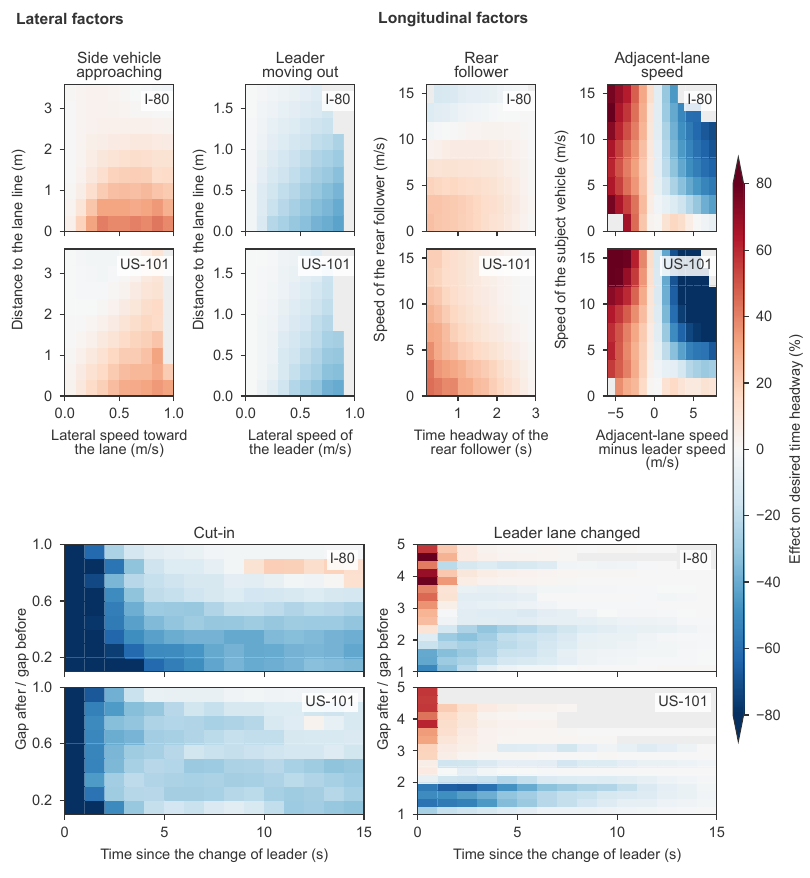}
\caption{Effects of the surrounding traffic factors on the desired time headway (median percentage change in each cell). Top: Shapley values of side vehicle approaching, leader moving out, rear follower and adjacent-lane speed. Bottom: change in the equivalent desired time headway for cut-in and leader lane changed, by the time since the change of leader and the ratio of the gap after the change to the gap before it.}
\label{fig:factor-effects}
\end{figure}

\paragraph{Parameter recovery} Appendix~\ref{app:recovery} reports a parameter-recovery test on synthetic data generated by DPM \citep{punzo2012,mo2021}. The test recovers the direction of the effects, the total effect $\phi(t)$ (correlation of 0.91 with the true total effect on both sites), the shape of the decrease of the remaining shares and the parameters $c_0$ and $\kappa$ of the lasting change. The size of the effects is underestimated, and the initial share of the transition, the time constant $\tau_c$ and the reaction delay of single drivers are not recovered. The effects in Fig.~\ref{fig:factor-effects} are interpreted by their direction and pattern, and their size and the quantities that are not recovered are not interpreted.

\paragraph{Side vehicle approaching and leader moving out} Fig.~\ref{fig:factor-effects} shows the effects learned by DPM trained on all subject vehicles of each site. For side vehicle approaching, the desired time headway increases on both sites as the side vehicle moves closer to the lane line at a higher lateral speed, most strongly within 0.4~m of the lane line; the follower opens the gap before the cut-in, so the side vehicle enters at a larger gap. For leader moving out, the desired time headway decreases on both sites as the leader moves closer to the lane line at a higher lateral speed; the follower closes up to a leader that is about to leave the lane and will no longer constrain it.

\paragraph{Cut-in and leader lane changed} The bottom rows of Fig.~\ref{fig:factor-effects} show the change in the equivalent desired time headway, which is the desired time headway that produces the same IDM acceleration as the transition and the lasting change. On both sites, the equivalent desired time headway drops to almost zero in the first 1 to 2~s after a cut-in and remains below the level without a cut-in over the 15~s shown, with larger decreases for larger gap reductions; the follower accepts the short gap without braking to restore its desired gap. In the transition network, the remaining share of the speed difference falls below a quarter of its initial value within 4~s, whereas more than half of the initial share of the gap remains after 8~s; the follower adapts to the speed of the new leader within a few seconds and to the shorter gap over a longer time. After the first seconds, the transition of the gap reduces the desired time headway and the lasting change increases it, giving a net reduction except for small gap reductions. The lasting change is larger for drivers with a shorter base time headway ($\kappa > 0$), so these drivers lengthen their headway more after a cut-in and the headways of different drivers become more similar.

For leader lane changed, the follower does not accelerate into a much larger gap at once after the leader leaves the lane. When the new leader is more than three times as far away as the old one, the equivalent desired time headway increases in the first 1 to 2~s and then returns to the level without a change of leader. When the gap increases by less than a factor of 2, it decreases for several seconds. In 82\% of these time steps, the new leader is slower than the old one; the follower keeps the smaller closing speed to the old leader for a few seconds and does not brake at once for the larger closing speed to the slower new leader.

\paragraph{Rear follower and adjacent-lane speed} Adjacent-lane speed has the same pattern on both sites in the top rows of Fig.~\ref{fig:factor-effects}. Drivers follow closer when the adjacent lanes are faster than the leader and keep a longer headway when they are slower, adjusting their headway to the speed of the adjacent lanes as well as to their leader. The decrease with faster adjacent lanes occurs at subject vehicle speeds above about 4~m/s and is absent at low speeds. The response to a close rear follower differs between the sites. For a rear follower with a time headway below 1~s, the desired time headway increases at all speeds on US-101, more strongly at lower speeds, whereas on I-80 it increases below 10~m/s and decreases above 12~m/s.

\subsection{Ablation study}
\label{sec:results-ablation}

We perform a knock-out ablation of the trained DPM on the lane samples without retraining. Removing the factors sets all surrounding traffic factors to their reference conditions ($\phi(t) = 0$, $c(t) = 0$, and the actual gap and speed difference in the IDM), estimates the base time headway of each driver again on the support set and leaves the residual network unchanged. Removing the residual network sets $r(t) = 0$, and removing both leaves the IDM component of DPM. Table~\ref{tab:ablation} gives the NRMSE in all simulated vehicles and in the factor groups defined as in Fig.~\ref{fig:error-factor}.

\begin{table}[!htb]
\centering
\caption{NRMSE of DPM and its knock-out variants in the lane samples, in all simulated vehicles and in the samples in which a surrounding traffic factor is present (mean over the five folds).}
\label{tab:ablation}
\footnotesize
\setlength{\tabcolsep}{3.5pt}
\begin{tabular}{llccccc}
\toprule
Site & Model & All samples & Cut-in & \makecell{Side vehicle\\approaching} & \makecell{Leader lane\\changed} & \makecell{Rear\\follower} \\
\midrule
I-80 & DPM (Ours) & 0.969 & 0.906 & 0.941 & 1.117 & 0.964 \\
 & w/o factors & 0.999 & 1.524 & 1.059 & 1.274 & 1.031 \\
 & w/o residual network & 1.317 & 1.201 & 1.259 & 1.350 & 1.275 \\
 & w/o both & 1.411 & 2.141 & 1.477 & 1.572 & 1.436 \\
\midrule
US-101 & DPM (Ours) & 0.777 & 0.798 & 0.774 & 0.920 & 0.794 \\
 & w/o factors & 0.868 & 1.264 & 0.921 & 1.118 & 0.907 \\
 & w/o residual network & 1.091 & 1.044 & 1.041 & 1.151 & 1.094 \\
 & w/o both & 1.325 & 1.790 & 1.342 & 1.465 & 1.371 \\
\bottomrule
\end{tabular}
\end{table}

Complete DPM has the lowest NRMSE. Removing all surrounding traffic factors increases the NRMSE in all samples by 3.1\% on I-80 and 11.7\% on US-101, with the largest increases in the samples with a cut-in (68\% and 58\%) and with leader lane changed (14\% and 22\%). Removing the transition and the lasting change after a cut-in increases the NRMSE in the samples with a cut-in by 57\% on I-80 and 37\% on US-101, which is most of the increase in this group. Among the factors of the effect network, adjacent-lane speed has the largest contribution (2.8\% and 13.1\% in all samples), and removing any other single factor changes the NRMSE in all samples by less than 1\%. Removing the residual network increases the NRMSE in all samples by 36\% on I-80 and 40\% on US-101.

\section{Simulation experiments}
\label{sec:sim}

\subsection{Simulation design}
\label{sec:sim-setup}

The simulation experiment uses the lane samples to examine the propagation of the error of a simulated vehicle to the vehicles behind it, the relation between gap and speed in steady following and the response of the followers to recorded cut-ins; because every simulated vehicle has a record, these properties are compared with the real traffic directly \citep{bhattacharyya2023}. We compare DPM with the IDM baseline, PERL \citep{long2025} and FollowNet LSTM \citep{chen2023a}, using the models of the five folds on both sites.

For all models, the acceleration of each vehicle is computed every 0.2~s from the simulated states of the vehicle and its surroundings, and positions and speeds are updated every 0.1~s with a ballistic scheme. Each vehicle uses the driver-specific parameters estimated from its own record (PERL uses one parameter set for all drivers).

\subsection{Reproduction of recorded traffic}
\label{sec:sim-scene}

\begin{figure}[!b]
\centering
\includegraphics[width=\textwidth]{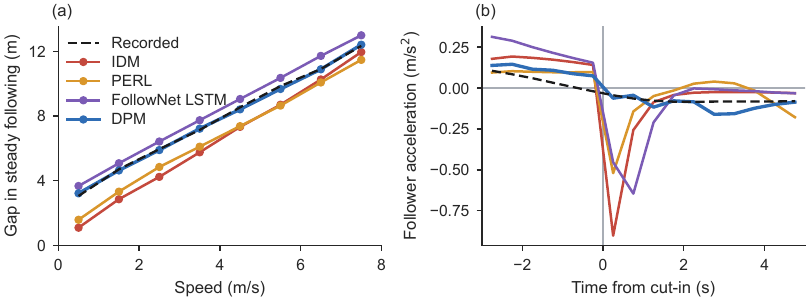}
\caption{Reproduction of the recorded traffic of I-80 with the models of the five folds: (a) median gap in steady following by speed and (b) mean acceleration of the followers of the recorded cut-ins.}
\label{fig:lane}
\end{figure}

Testing the models of the five folds on the lane samples of the test vehicles gives 51,687 simulated vehicles on I-80 and 53,666 on US-101, plus 1863 and 1460 followers of recorded cut-ins simulated over their event samples. Table~\ref{tab:lane} summarizes the results on both sites, and Fig.~\ref{fig:lane} shows those on I-80.

\begin{table}[!htb]
\centering
\caption{Reproduction of recorded traffic with all vehicles of a lane simulated (mean over the five folds). Braking is the share of the followers of recorded cut-ins whose largest deceleration over 0.5~s exceeds 3~m/s$^2$.}
\label{tab:lane}
\footnotesize
\setlength{\tabcolsep}{5pt}
\begin{tabular}{llcccc}
\toprule
 & & \multicolumn{2}{c}{Followers of cut-ins} & Steady & Standing \\
\cmidrule(lr){3-4}
Site & Model & NRMSE & Braking (\%) & following (m) & gap (m) \\
\midrule
I-80 & Recorded & -- & 0.0 & $2.63 + 1.30v$ & 2.65 \\
 & IDM & 1.338 & 9.2 & $0.44 + 1.52v$ & 0.76 \\
 & PERL & 1.018 & 4.5 & $1.18 + 1.37v$ & 0.93 \\
 & FollowNet LSTM & 1.318 & 0.0 & $3.07 + 1.33v$ & 3.03 \\
 & DPM (Ours) & 0.899 & 0.7 & $2.65 + 1.29v$ & 2.39 \\
\midrule
US-101 & Recorded & -- & 0.2 & $2.88 + 1.26v$ & 2.81 \\
 & IDM & 1.203 & 11.0 & $0.75 + 1.26v$ & 1.00 \\
 & PERL & 0.843 & 5.7 & $1.46 + 1.23v$ & 1.26 \\
 & FollowNet LSTM & 1.098 & 0.0 & $3.80 + 1.23v$ & 3.28 \\
 & DPM (Ours) & 0.825 & 1.6 & $3.06 + 1.27v$ & 2.86 \\
\bottomrule
\end{tabular}
\end{table}

From the vehicles directly behind a recorded vehicle to those with six or more simulated vehicles ahead, the NRMSE increases by 2\% for DPM and by 13\% to 25\% for the baselines on I-80, and by 9\% for DPM and by 25\% to 37\% for the baselines on US-101. The accumulation of errors along the lane \citep{bhattacharyya2023} is therefore smallest for DPM, whose surrounding traffic factors and residual network are trained with all vehicles of a lane simulated.

Fig.~\ref{fig:lane}(a) shows the median gap in speed classes of 1~m/s during steady following in the last 5~s of the simulation, defined as time steps with a speed difference to the leader below 0.5~m/s and a speed change below 0.3~m/s over 1~s. On both sites, the line fitted to these medians and the median gap between standing vehicles of DPM are close to those of the records (Table~\ref{tab:lane}). At low speeds, the vehicles follow 1.4 to 2.2~m closer than recorded under the IDM and PERL and 0.4 to 0.9~m farther under FollowNet LSTM. DPM reproduces the recorded relation between gap and speed, which determines the density of congested traffic, a macroscopic characteristic of the traffic stream. In DPM, the minimum gap is taken from the gaps between standing vehicles in the data, whereas the IDM and PERL estimate it from the trajectory error.

For the followers of recorded cut-ins, DPM has the lowest NRMSE on both sites (Table~\ref{tab:lane}). The share of followers whose largest deceleration over 0.5~s exceeds 3~m/s$^2$ is 0.7\% on I-80 and 1.6\% on US-101 under DPM, compared with 4.5\% to 11.0\% under the IDM and PERL and 0.0\% and 0.2\% in the records. Under FollowNet LSTM, no follower brakes this hard, and the NRMSE of its followers is close to that of the IDM. Fig.~\ref{fig:lane}(b) shows the mean acceleration of the followers on I-80 from 3~s before to 5~s after the cut-in, for the 1464 cut-ins whose simulation covers this period. The recorded followers reduce their acceleration before the cut-in and stay between $-0.04$ and $-0.08$~m/s$^2$ afterwards. Under the IDM, PERL and FollowNet LSTM, the followers keep accelerating until the cut-in and then brake sharply, with the lowest mean acceleration of $-0.90$, $-0.52$ and $-0.65$~m/s$^2$. Under DPM, the acceleration decreases before the cut-in and is $-0.06$~m/s$^2$ in the first half second after it; DPM anticipates the cut-in through side vehicle approaching and adjusts to the short gap gradually through the transition after the cut-in.

\begin{figure}[!t]
\centering
\includegraphics[width=\textwidth]{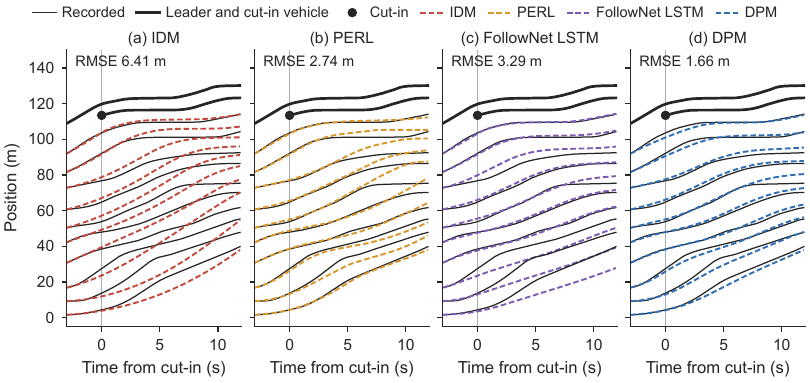}
\caption{Trajectories around one recorded cut-in on I-80, with the follower and the nine vehicles behind it simulated from 3~s before the cut-in by (a) the IDM, (b) PERL, (c) FollowNet LSTM and (d) DPM. Thin solid lines show recorded trajectories, thick lines show the previous leader and the cut-in vehicle, the dot marks the cut-in, and dashed lines show simulated trajectories. Each panel gives the mean position RMSE of the simulated vehicles.}
\label{fig:cutin-traj}
\end{figure}

Fig.~\ref{fig:cutin-traj} shows the response to one recorded cut-in on I-80 and its propagation to the vehicles behind the follower; the follower and the vehicles directly behind it are simulated together for 15~s starting 3~s before the cut-in, while all other vehicles move as recorded. The cut-in is selected by a rule fixed before the comparison: among the 162 cut-ins of Fig.~\ref{fig:lane}(b) with at least five simulated vehicles directly behind the follower and no lane change between them, it has the ratio of the gap after the cut-in to the gap before it closest to the median (0.45). The follower drives at 2.9~m/s, the cut-in reduces its gap from 11.7~m to 5.2~m, and nine test vehicles follow it. The recorded follower comes almost to a standstill about 6~s after the cut-in, and the vehicles behind it slow down in turn. The largest deceleration of the follower is 0.67~m/s$^2$ in the record and 0.87~m/s$^2$ under DPM, against 1.47 to 2.68~m/s$^2$ under the baselines, and DPM has the lowest mean position RMSE of the simulated vehicles. On US-101, the cut-in selected by the same rule has a gap of 24.6~m at 14.4~m/s, and the largest deceleration of the follower is below 0.3~m/s$^2$ in the record and under all models.

\section{Discussion and limitations}
\label{sec:discussion}

\paragraph{Interpretability} In DPM, the influence of surrounding vehicles is expressed as a change of the desired time headway, a quantity with a behavioral meaning, and this change is attributed to each factor at each time step (Fig.~\ref{fig:factor-effects}). In hybrid models that learn only a residual, surrounding vehicles change only the acceleration correction, which cannot be read in this way. Expressing the effects in the desired time headway allows a comparison with independent empirical findings. Side vehicle approaching increases the desired time headway as the side vehicle approaches the lane line, which agrees with the anticipation of lane changes by the follower \citep{zheng2013}. After a cut-in, the follower adapts to the speed of the new leader within a few seconds and takes over the shorter gap over a longer time, which agrees with the relaxation reported from trajectory data \citep{zheng2013,duret2011,keane2021}. The lasting change is larger for drivers with a shorter base time headway, which agrees with the regression toward the average driver reported by \citet{zheng2013}. Faster adjacent lanes reduce the desired time headway on both sites, consistent with detector-based evidence \citep{ponnu2015,ponnu2017}. On I-80, a close rear follower at high speed reduces the desired time headway, which agrees with the shorter time headway of tailgated drivers \citep{liu2025a}. On US-101, a close rear follower increases the desired time headway, so this effect differs between the sites. The parameter-recovery test confirms the direction of the effects and the total effect, and the quantities that it does not recover are not interpreted. A learned CF model with an interpretable intermediate quantity can be checked against empirical findings and by parameter recovery. A model in which surrounding vehicles enter only a learned acceleration cannot be checked in these two ways.

\paragraph{Implications} Microscopic traffic simulators represent the interactions with lane-changing vehicles by rules added to a CF model, such as relaxation and cooperation \citep{schakel2012,keane2021}. DPM learns these responses from trajectory data as changes of the desired time headway and of the perceived gap and speed difference; the followers of DPM reduce their acceleration before a recorded cut-in and take over the short gap gradually, as the recorded drivers do, whereas the followers of the IDM and PERL brake sharply after the cut-in. The results also concern the training of hybrid CF models intended for traffic simulation. PERL, which is trained on single-vehicle samples, has a higher NRMSE than DPM with all vehicles of a lane simulated. The closed-loop training on lane samples used for DPM can be applied to other hybrid models. For applications that need a control law that can be inspected, such as the car-following control of automated vehicles, the residual network can be removed; the remaining model is an IDM whose desired time headway changes with the surrounding traffic factors.

\paragraph{Limitations and future work} DPM is trained and tested on two congested freeway sites of the NGSIM data (I-80 and US-101), so free-flow traffic and other road types are not covered. Future work will extend training and evaluation to these conditions. In addition, the simulation experiments are short, consisting of 15~s lane samples on the recorded scenes. Future work will combine DPM with a lane-changing model and evaluate it in a full traffic simulation of a road network over longer periods.

\section{Conclusion}
\label{sec:conclusion}

This paper proposed the Dynamic Perception Model (DPM), a hybrid CF model built on the IDM in which drivers respond to traffic beyond the leader. Each surrounding traffic factor is modeled as a change in the driver's car-following logic through the desired time headway, and a change of leader shifts the perceived gap and speed difference gradually. Expressing these responses through interpretable model quantities makes the learned car-following behavior verifiable. On two NGSIM freeway sites, the learned effects agree with separate empirical studies. DPM is trained in three stages that learn car-following logic from basic to complex levels. With whole lanes simulated, DPM has the lowest NRMSE on both sites, reproduces the recorded relation between gap and speed, and has fewer hard brakes after cut-ins than the IDM and PERL. Combining interpretability, behavioral adaptability, response to surrounding traffic, and macroscopic traffic fidelity, DPM provides an interpretable and reliable CF model for multi-lane traffic simulation.

\section*{CRediT authorship contribution statement}
\textbf{Yan Chen:} Conceptualization, Data curation, Formal analysis, Investigation, Methodology, Software, Validation, Visualization, Writing (original draft).
\textbf{Yunmei Liu:} Conceptualization, Methodology, Validation, Funding acquisition, Project administration, Resources, Supervision, Writing (review and editing).

\section*{Declaration of competing interest}
The authors declare that they have no known competing financial interests or personal relationships that could have appeared to influence the work reported in this paper.

\section*{Declaration of generative AI and AI-assisted technologies in the manuscript preparation process}
During the preparation of this work, the authors used Claude in order to help with code, grammar and formatting checks. After using this tool, the authors reviewed and edited the content as needed and take full responsibility for the content of the published article.

\section*{Data availability}
{\leavevmode\raggedright The NGSIM trajectory data are publicly available at \url{https://data.transportation.gov/stories/s/Next-Generation-Simulation-NGSIM-Open-Data/i5zb-xe34/}.\par}

\section*{Funding}
This research did not receive any specific grant from funding agencies in the public, commercial, or not-for-profit sectors.

\section*{Acknowledgements}
This research was made possible, in part, by the Advanced Computing Core at the University of Louisville [RRID:SCR\_028060]. The models were trained and evaluated on its Zurada high-performance computing system.

\FloatBarrier
\bibliography{references}
\bibliographystyle{icml2026}

\clearpage
\appendix
\setcounter{table}{0}
\renewcommand{\thetable}{\thesection.\arabic{table}}
\renewcommand{\theHtable}{\thesection.\arabic{table}}
\section{Parameter recovery test}
\label{app:recovery}

\begin{table}[!htb]
\centering
\caption{Parameter recovery on the synthetic data: correlation and slope of the estimated on the true effects, correlation of the remaining shares and of the driver-specific parameters, and true and estimated parameters of the lasting change. The true $c_0$ is converted to the reference time headway $T_{\mathrm{ref}}$ of the estimated model.}
\label{tab:recovery}
\footnotesize
\setlength{\tabcolsep}{8pt}
\begin{tabular}{lcccc}
\toprule
 & \multicolumn{2}{c}{I-80} & \multicolumn{2}{c}{US-101} \\
\cmidrule(lr){2-3}\cmidrule(lr){4-5}
 & Correlation & Slope & Correlation & Slope \\
\midrule
\multicolumn{5}{l}{\textit{Effects at each time step}} \\
Side vehicle approaching & 0.85 & 0.68 & 0.82 & 0.51 \\
Leader moving out & 0.90 & 0.53 & 0.66 & 0.18 \\
Rear follower & 0.91 & 1.08 & 0.76 & 0.57 \\
Adjacent-lane speed & 0.92 & 0.87 & 0.91 & 0.65 \\
Truck leader & 0.62 & 0.39 & 0.43 & 0.15 \\
Total effect $\phi$ & 0.91 & 0.85 & 0.91 & 0.68 \\
\midrule
\multicolumn{5}{l}{\textit{Remaining shares of the transition network (correlation)}} \\
Cut-in, gap & \multicolumn{2}{c}{0.95} & \multicolumn{2}{c}{0.71} \\
Cut-in, speed difference & \multicolumn{2}{c}{0.90} & \multicolumn{2}{c}{0.42} \\
Leader lane changed, gap & \multicolumn{2}{c}{0.79} & \multicolumn{2}{c}{0.89} \\
Leader lane changed, speed difference & \multicolumn{2}{c}{0.67} & \multicolumn{2}{c}{0.73} \\
\midrule
\multicolumn{5}{l}{\textit{Driver-specific parameters (correlation)}} \\
Base time headway $T_i^{0}$ & \multicolumn{2}{c}{0.90} & \multicolumn{2}{c}{0.85} \\
Maximum acceleration $a_i^{0}$ & \multicolumn{2}{c}{0.55} & \multicolumn{2}{c}{0.44} \\
Reaction delay $\tau_{r,i}$ & \multicolumn{2}{c}{0.04} & \multicolumn{2}{c}{$-0.01$} \\
\midrule
\multicolumn{5}{l}{\textit{Lasting change after a cut-in (true / estimated)}} \\
$c_0$ & \multicolumn{2}{c}{$-0.40$ / $-0.39$} & \multicolumn{2}{c}{$-0.44$ / $-0.38$} \\
$\kappa$ & \multicolumn{2}{c}{0.17 / 0.22} & \multicolumn{2}{c}{0.08 / 0.08} \\
$\tau_c$ (s) & \multicolumn{2}{c}{2.0 / 8.6} & \multicolumn{2}{c}{2.0 / 8.2} \\
\bottomrule
\end{tabular}
\end{table}

A parameter-recovery test on synthetic data verifies which effects of the surrounding traffic factors and which model parameters can be identified from trajectory data \citep{punzo2012,mo2021}. On each site, the trajectories of the subject vehicles are generated in the recorded scenes by DPM trained on all subject vehicles without the residual network, and a time-correlated random acceleration with a standard deviation of 0.38~m/s$^2$ is added, which matches the acceleration error of the trained model on the recorded data. DPM is then trained on the synthetic data with Stages 1 and 2 on single-vehicle samples and compared with the generating model in Table~\ref{tab:recovery}.

For the total effect $\phi(t)$, the correlation between the estimated and true effects is 0.91 on both sites, and the slopes of the estimated on the true effects are below 1 for all factors except the rear follower on I-80. The direction of the effects and the total effect are therefore recovered, and the size of the effects is underestimated, more on US-101 than on I-80. The shape of the decrease of the remaining shares in the transition network, $c_0$ and $\kappa$ of the lasting change and the base time headway of each driver are recovered. The initial share of the transition (0.40 against the true 0.77 after a cut-in on I-80 that halves the gap at 8~m/s), the time constant $\tau_c$ and the reaction delay of single drivers are not recovered.

\end{document}